\documentclass[11pt,letterpaper]{article}

\usepackage[margin=0.8in]{geometry}
\usepackage{amsmath,amssymb}
\usepackage{graphicx}
\usepackage{booktabs,multirow,makecell}
\usepackage{xcolor}
\usepackage[font=small,labelfont=bf]{caption}
\usepackage[authoryear,round]{natbib}
\usepackage[hidelinks]{hyperref}
\graphicspath{{Figure/}}
\hypersetup{
    pdftitle={GLDNet: Lightweight Thermal Image Super-Resolution via Efficient Global-Local Decoupled Modeling},
    pdfauthor={Chongcong Jiang and Hong Wu}
}

\title{GLDNet: Lightweight Thermal Image Super-Resolution via Efficient Global-Local Decoupled Modeling}
\author{Chongcong Jiang\textsuperscript{1}
  \and Hong Wu\textsuperscript{2}\thanks{Corresponding author.}}
\date{\small
  University of Electronic Science and Technology of China, Chengdu, China\\[0.4em]
  \href{mailto:jiangchongcong@gmail.com}{\nolinkurl{jiangchongcong@gmail.com}}\textsuperscript{1}
  \qquad
  \href{mailto:hwu@uestc.edu.cn}{\nolinkurl{hwu@uestc.edu.cn}}\textsuperscript{2}
}

\begin{document}
\ifdefined\XeTeXversion
    
\fi
\maketitle

\begin{abstract}
Thermal image super-resolution (TISR) aims to recover spatial details from the inherently low-resolution outputs of thermal cameras. However, achieving high reconstruction quality under limited computational resources remains challenging, particularly for applications requiring efficient inference. To address this challenge, we propose the Global--Local Decoupled Network (GLDNet), a lightweight deep-learning architecture for TISR that explicitly decouples global and local feature modeling and assigns an efficient operator to each. Specifically, each GLD block consists of a Global--Local Modeling (GLM) module and a Multi-Kernel Gated Refinement (MKGR) module. The GLM module decomposes feature maps into low- and high-frequency components using the Discrete Cosine Transform (DCT). We introduce an Adaptive Cosine Neural Operator (ACNO), which adapts the Adaptive Fourier Neural Operator (AFNO) by replacing the Fourier transform with the DCT. ACNO performs spectral-domain global modeling on the low-frequency component, while lightweight depthwise convolution refines local details in the high-frequency component. The MKGR module employs multi-kernel gating to selectively enhance salient thermal features while suppressing less informative responses. By stacking multiple GLD blocks within a residual framework, GLDNet provides an effective and computationally efficient architecture for TISR. Extensive experiments on standard TISR benchmarks demonstrate that GLDNet achieves state-of-the-art reconstruction performance among representative lightweight methods, offering a favorable trade-off between reconstruction accuracy and computational cost. These results highlight its potential as an efficient super-resolution solution for resource-constrained thermal imaging applications. The source code is available at \url{https://github.com/jiangchongcong/GLDNet}.

\end{abstract}

\begin{quotation}
  \par
\end{quotation}

\section{Introduction}
\label{sec:intro}
Thermal (infrared) imaging enables reliable perception under challenging conditions such as insufficient illumination and adverse weather, making it valuable for applications including surveillance~\citep{liu2016multispectral}, autonomous driving~\citep{munir2022exploring}, and industrial inspection~\citep{liu2015integrated}. However, thermal cameras typically provide much lower spatial resolution than RGB cameras due to sensor technology limitations and manufacturing constraints. The production of high-resolution thermal sensors remains expensive and technologically demanding. Thermal image super-resolution (TISR) therefore offers an attractive algorithmic solution by reconstructing high-resolution (HR) thermal images from their low-resolution (LR) counterparts without requiring costly sensor upgrades. Nevertheless, achieving high reconstruction quality with limited computational and memory resources remains an important challenge for practical TISR applications.

\begin{figure}
\centering
\ifdefined\XeTeXversion\fi
\includegraphics[width=\linewidth]{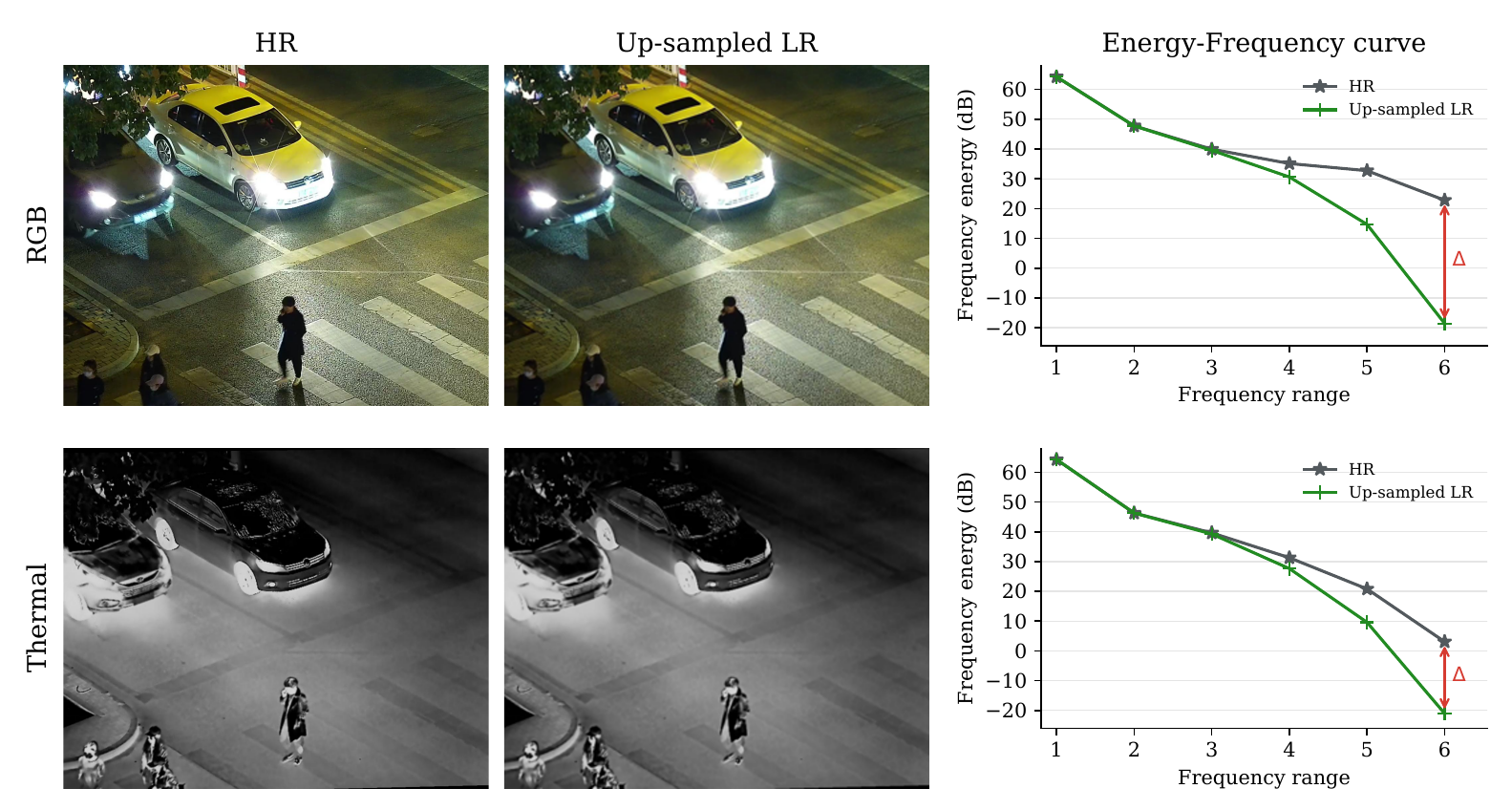}
\caption{Illustrative frequency analysis of HR and upsampled-LR RGB and thermal images. The first row shows a representative RGB image pair, and the second row shows a representative thermal image pair. For each pair, the HR and upsampled-LR images are accompanied by their corresponding energy-frequency curves. The curves show the average DCT coefficient energy within six frequency bands, ordered from low to high frequency. Arrows highlight the energy gaps in the highest-frequency band. Note that the energy uses a logarithmic scale.}
\label{fig:low_high}
\ifdefined\XeTeXversion\fi
\end{figure}

Recent advances in deep learning have significantly improved the performance of super-resolution for visible-light images~\citep{dong2016accelerating,shi2016real,lim2017enhanced,zhang2018image,hui2019lightweight,liu2020residual}. However, thermal imagery exhibits distinct characteristics, including low contrast, low signal-to-noise ratio, blurred edges, and limited texture details, making TISR particularly challenging. Early deep learning-based TISR methods primarily rely on convolutional neural networks (CNNs)~\citep{he2018cascaded,rivadeneira2019thermal,prajapati2021channel,fan2021infrared,zhang2023thermal,yuan2024gradient}. Although CNNs are computationally efficient and effective at extracting local features, their limited receptive fields make it difficult to capture long-range dependencies, which are important for recovering large-scale structures and homogeneous regions in thermal images. Vision Transformers~\citep{dosovitskiy2020image,liu2021swin} address this limitation by modeling global interactions through self-attention, leading to improved structural representation in both visible-light image super-resolution~\citep{liang2021swinir,chen2023activating,chen2023dual} and TISR~\citep{liang2023dasr,huang2024infrared,shi2024swinibsr}. However, self-attention incurs substantial computational and memory costs, limiting its suitability for efficient TISR. Moreover, recent studies~\citep{dong2023multi,park2022vision} suggest that Transformer-based models may favor low-frequency information, potentially resulting in over-smoothed reconstructions. Although recent methods~\citep{zhang2024hit,dai2024freqformer,zheng2024smfanet,liu2025catanet} have explored more efficient architectures, effectively capturing global structures while preserving local details under tight computational constraints remains challenging.

From a frequency perspective, low- and high-frequency components provide complementary information for thermal image reconstruction. Low-frequency components mainly represent smoothly varying intensity distributions and large-scale scene structures, whereas high-frequency components capture rapid local variations, particularly around object boundaries and fine details~\citep{suryanarayana2019infrared,yang2020deep}. These components therefore call for different modeling strategies: long-range dependency modeling is beneficial for capturing global structures, while local operators can efficiently refine spatial details. Furthermore, the frequency characteristics of thermal images differ from those of visible-light images. As illustrated by the representative examples in Fig.~\ref*{fig:low_high}, the frequency-energy curves exhibit not only a relatively weaker HR energy but also a smaller HR--LR gap in the high-frequency region for the thermal image than for the corresponding visible-light image. This observation suggests that extensive high-frequency reconstruction may be less demanding for thermal images, motivating a lightweight local refinement strategy for this frequency component. Meanwhile, effective modeling of low-frequency components remains important for recovering global structures and maintaining structural consistency.

\begin{figure}
\centering
\includegraphics[width=\textwidth]{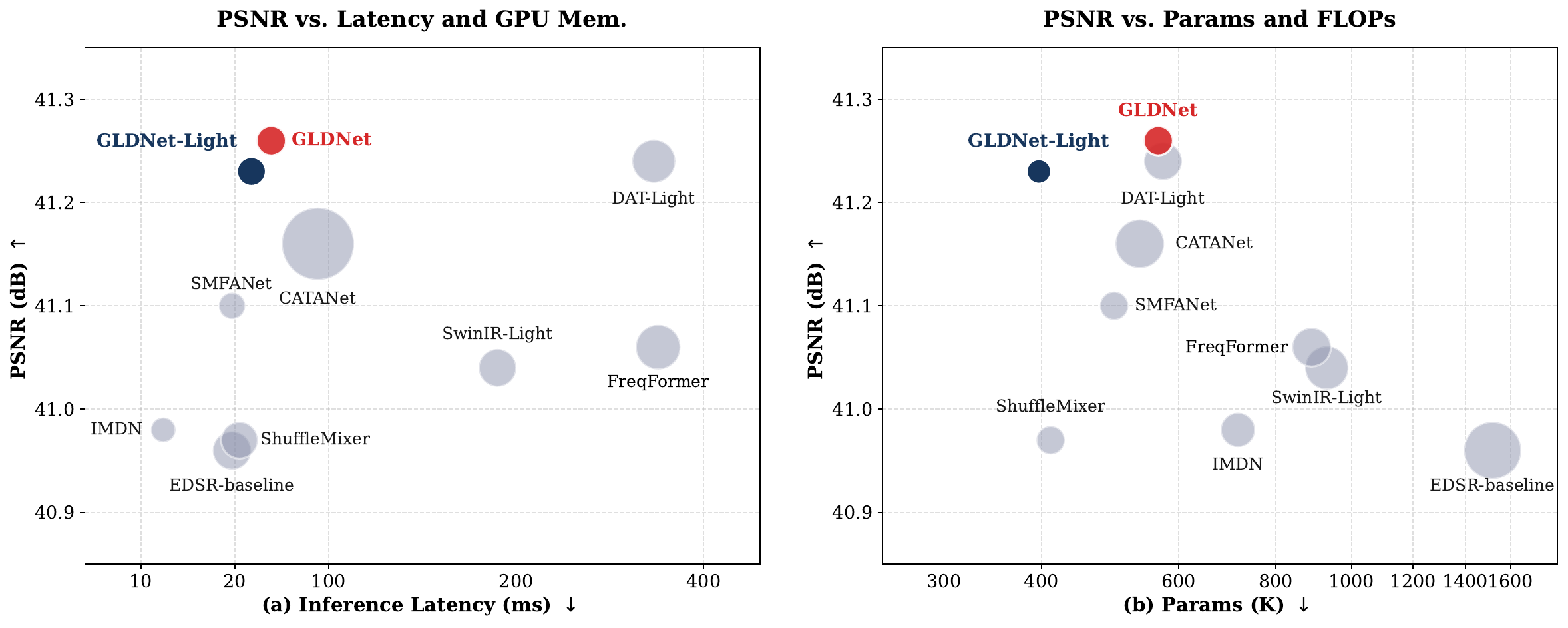}
\caption{Performance--efficiency comparison on LLVIP for $\times 4$ SR. (a) PSNR versus inference latency, with circle area denoting peak GPU memory. (b) PSNR versus parameters, with circle area denoting FLOPs. Latency and FLOPs are measured on an NVIDIA GeForce RTX 4090 for reconstructing a $1280 \times 720$ HR image.}
\label{fig:performance}
\end{figure}

Frequency-domain neural operators~\citep{li2020fourier,rao2021global,guibas2021adaptive} offer an alternative to self-attention for efficient global modeling by performing feature interactions in the spectral domain. In particular, the Adaptive Fourier Neural Operator (AFNO)~\citep{guibas2021adaptive} employs block-wise channel mixing and soft-thresholding to efficiently model global dependencies. However, its use of the fast Fourier Transform (FFT) involves complex-valued spectral coefficients. The Discrete Cosine Transform (DCT) provides a real-valued alternative with a strong energy-compaction property, concentrating much of the signal energy in low-frequency coefficients. Moreover, its even-extension assumption, in contrast to the periodic extension associated with the FFT, can be more suitable for representing non-periodic feature maps. These properties make the DCT a natural choice for separating low- and high-frequency components and performing efficient spectral-domain global modeling.

Motivated by these observations, we propose the \textit{Global--Local Decoupled Network} (GLDNet), a lightweight architecture that explicitly separates global and local feature modeling and assigns an efficient operator to each component. Specifically, each GLD block consists of a \textit{Global--Local Modeling} (GLM) module and a \textit{Multi-Kernel Gated Refinement} (MKGR) module. The GLM module decomposes feature maps into low- and high-frequency components via the DCT and processes them through dedicated branches. We introduce an \textit{Adaptive Cosine Neural Operator} (ACNO), which adapts AFNO by replacing its Fourier transform with the DCT, to capture long-range dependencies in the low-frequency branch. Meanwhile, a lightweight depthwise convolution performs local refinement in the high-frequency branch. This design assigns spectral-domain global modeling to low-frequency components and spatial-domain local refinement to high-frequency components, providing an efficient way to capture complementary image structures. To further enhance feature representation and suppress noise inherent in thermal images, the MKGR module employs multi-kernel convolutional gating to adaptively enhance salient thermal structures while attenuating less informative responses. By stacking multiple GLD blocks within a residual framework, GLDNet provides an effective and computationally efficient architecture for TISR.

Extensive experiments on standard thermal image super-resolution benchmarks demonstrate that GLDNet achieves state-of-the-art reconstruction performance among representative lightweight methods while offering a favorable trade-off between reconstruction accuracy and computational cost, as illustrated in Fig.~\ref{fig:performance}. These results validate the effectiveness of combining DCT-based global modeling with lightweight local refinement for efficient thermal image super-resolution.

Our contributions are summarized as follows:
\begin{itemize}
\item We propose GLDNet, a lightweight Global--Local Decoupled Network that explicitly separates global and local feature modeling, achieving a favorable trade-off between reconstruction accuracy and computational efficiency.
\item We introduce a \textit{Global--Local Modeling} (GLM) module that assigns Adaptive Cosine Neural Operator (ACNO) to low-frequency components for global modeling and depthwise convolution to high-frequency components for local refinement.
\item We present a \textit{Multi-Kernel Gated Refinement} (MKGR) module that employs multi-kernel convolutional gating to adaptively enhance salient thermal structures while suppressing less informative responses.
\item Extensive experiments demonstrate the effectiveness of GLDNet, achieving state-of-the-art reconstruction performance among lightweight TISR methods with competitive computational complexity.
\end{itemize}

\section{Related Work}

\subsection{Single Image Super-Resolution}
We briefly review single image super-resolution (SISR) methods for visible-light and thermal images, focusing on CNN-based, Transformer-based, and efficient approaches. GAN-based methods are beyond the scope of this review, as our focus is on deterministic architectures for computationally efficient reconstruction.

\noindent \textbf{CNN-Based Super-Resolution.}
CNN-based methods have long been a dominant paradigm for image super-resolution due to their strong capability in local feature modeling. Early works such as FSRCNN~\citep{dong2016accelerating} and ESPCN~\citep{shi2016real} improved efficiency by extracting features in the low-resolution space and performing upsampling at the final stage. Subsequently, deeper residual networks, including EDSR~\citep{lim2017enhanced} and RCAN~\citep{zhang2018image}, significantly improved reconstruction quality. CARN~\citep{ahn2018fast} introduced local and global cascading mechanisms for multi-level feature reuse, while IMDN~\citep{hui2019lightweight} and RFDN~\citep{liu2020residual} enhanced efficiency through information distillation and residual feature aggregation. ShuffleMixer~\citep{sun2022shufflemixer} further enlarged the receptive field using large-kernel depthwise convolutions with channel splitting and shuffling. Hwang et al.~\citep{hwang2024fusing} introduced frequency decomposition to separate high- and low-frequency features, followed by bidirectional global--local feature extraction and fusion.

Early thermal image super-resolution methods largely adapted CNN architectures developed for visible-light images, including cascaded networks with multi-scale receptive fields~\citep{he2018cascaded} and deep CNNs incorporating residual and dense connections~\citep{rivadeneira2019thermal}. TherISuRNet~\citep{chudasama2020therisurnet} introduced progressive upsampling and asymmetric residual learning, together with dedicated low- and high-frequency feature extraction. More recent methods have explored architectures tailored to thermal and infrared imagery, using channel-split convolutions~\citep{prajapati2021channel}, progressive compact distillation~\citep{fan2021infrared}, multi-path residual attention~\citep{zhang2023thermal}, and gradient-aware residual attention~\citep{yuan2024gradient}.

Despite their success, CNN-based methods are inherently limited by their local receptive fields, which restrict their ability to capture long-range dependencies. Expanding the receptive field typically requires deeper architectures, larger kernels, or additional modules, leading to increased computational cost and memory consumption.

\noindent \textbf{Transformer-Based Super-Resolution.}
Transformer/self-attention based methods have advanced image super-resolution through their ability to model long-range dependencies. SwinIR~\citep{liang2021swinir} introduced shifted-window self-attention for image restoration, while HAT~\citep{chen2023activating} and DAT~\citep{chen2023dual} further enhanced feature interaction and texture reconstruction.

These architectures have also been extended to thermal image super-resolution, where global context modeling is useful for capturing large homogeneous regions and spatial structures. Representative methods include DASR~\citep{liang2023dasr}, SwinAIR~\citep{huang2024infrared}, and SwinIBSR~\citep{shi2024swinibsr}. However, their modeling capacity typically comes with considerable computational and memory overhead, motivating more efficient alternatives.

\noindent \textbf{Efficient Solutions.}
Recent studies have explored lightweight architectures to improve the performance--efficiency trade-off in both visible-light and thermal image super-resolution. Among CNN-based approaches, FADN~\citep{xie2021learning} employs learnable frequency-aware masks to allocate computational resources across frequency regions, assigning more computationally intensive operations to high-frequency regions and lighter operations to low-frequency regions. SMFANet~\citep{zheng2024smfanet} improves efficiency through compact feature modulation and lightweight convolutions. Efficient Transformer and hybrid architectures, including ESRT~\citep{lu2022transformer}, ELAN~\citep{zhang2022efficient}, NGswin~\citep{choi2023n}, Omni-SR~\citep{wang2023omni}, FreqFormer~\citep{dai2024freqformer}, HiT-SR~\citep{zhang2024hit}, and CATANet~\citep{liu2025catanet}, reduce attention overhead while retaining effective feature interaction. In particular, FreqFormer combines frequency decomposition with attention and frequency-aware feature aggregation to enhance detail reconstruction.

Although some methods explore frequency-aware or global--local modeling, their operator designs are not specifically tailored to the frequency characteristics of thermal images. In contrast to the high-frequency-oriented computational allocation in FADN, our GLDNet adopts a distinct operator assignment strategy: ACNO performs spectral-domain global modeling on low-frequency components, while lightweight depthwise convolution refines high-frequency details in the spatial domain. This design is motivated by the relatively weaker high-frequency content and smaller HR--LR high-frequency differences observed in thermal images compared with visible-light images.

\subsection{Fourier Transform-Based Neural Operators}
CNNs are constrained by local receptive fields, whereas self-attention in Transformer has quadratic complexity with respect to the number of tokens. Fourier transform-based neural operators, including FNO~\citep{li2020fourier}, GFNet~\citep{rao2021global}, and AFNO~\citep{guibas2021adaptive}, offer an alternative by modeling global interactions in the frequency domain. Their Fourier transforms have a complexity of $\mathcal{O}(N\log N)$, where $N$ denotes the number of spatial tokens, while the overall computational cost also depends on the subsequent spectral operations.

The Fourier Neural Operator (FNO)~\citep{li2020fourier} was originally proposed for solving partial differential equations by learning mappings among infinite-dimensional function spaces. When extended to image modeling, images are treated as discretized functions on a two-dimensional domain, and FNO performs full channel-wise transformations on all frequency modes, enabling strong cross-channel interactions at considerable computational cost. Global Filter Networks (GFNet)~\citep{rao2021global} adapt this idea to vision tasks with learnable element-wise spectral filters, which are computationally efficient but perform no channel-mixing, limiting cross-channel interaction. The Adaptive Fourier Neural Operator (AFNO)~\citep{guibas2021adaptive} improves this capacity--efficiency trade-off by introducing block-diagonal weight structures for efficient channel mixing together with soft-thresholding that promotes sparsity in frequency modes, striking a favorable balance and serving as a practical alternative to self-attention.

Despite their effectiveness, FFT-based operators have properties that are less suited to our spectral modeling design. First, the FFT produces complex-valued coefficients, requiring the handling of real and imaginary components, whereas the DCT provides a purely real-valued representation. Second, the periodic extension associated with the FFT may introduce discontinuities or wrap-around effects for non-periodic feature maps, whereas the DCT corresponds to an even (mirror) extension. These considerations motivate our \textit{Adaptive Cosine Neural Operator} (ACNO), which adapts AFNO~\citep{guibas2021adaptive} by replacing its FFT with the DCT.

Moreover, the DCT exhibits strong energy compaction, concentrating dominant signal content in low-frequency coefficients. This property provides a natural basis for our global--local modeling strategy: ACNO processes the low-frequency component to capture long-range dependencies, while lightweight depthwise convolution refines local details in the high-frequency component. By combining spectral-domain global modeling with spatial-domain local refinement, GLDNet assigns operators according to the distinct characteristics of different frequency components.

\section{Method}
\subsection{Overall Architecture}
\label{subsec:architecture}

\begin{figure}
\centering
\includegraphics[width=\textwidth,height=0.70\textheight,keepaspectratio]{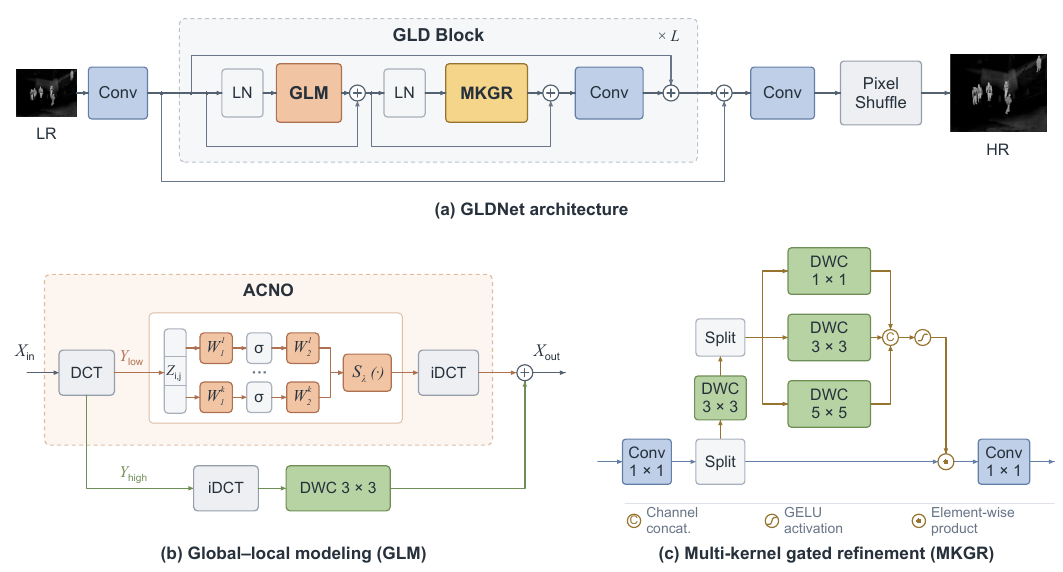}
\caption{Overview of GLDNet and its main components. (a) GLDNet architecture with stacked residual GLD blocks. (b) Global--Local Modeling (GLM), which uses DCT-based frequency decomposition, ACNO for low-frequency global modeling, and depth-wise convolution for high-frequency local refinement. (c) Multi-Kernel Gated Refinement (MKGR), which uses multi-kernel depth-wise convolutions to generate an adaptive gate for feature refinement.}
\label{fig:gldnet}
\end{figure}

Self-attention is effective at modeling non-local dependencies, but its computational complexity grows quadratically with the number of tokens. To enable efficient global modeling, we propose the Adaptive Cosine Neural Operator (ACNO), a DCT-domain adaptation of AFNO~\citep{guibas2021adaptive}, as an alternative to self-attention. However, ACNO primarily models global interactions in the frequency domain and may not adequately capture fine-grained local spatial details. We therefore explicitly decouple global and local structure modeling and assign a computationally efficient operator to each.

GLDNet reconstructs a high-resolution (HR) thermal image $I_{HR} \in \mathbb{R}^{sH \times sW \times C_{in}}$ from a low-resolution (LR) input $I_{LR} \in \mathbb{R}^{H \times W \times C_{in}}$, where $s$ is the upscaling factor and $C_{in}$ is the number of input channels.

As illustrated in Fig.~\ref{fig:gldnet}(a), the input image $I_{LR}$ is first Z-score normalized to stabilize training. A $3 \times 3$ convolution is then applied to extract shallow features $X \in \mathbb{R}^{H \times W \times C}$. These features are passed through $L$ stacked GLD blocks to produce deep representations. Each GLD block consists of a Global--Local Modeling (GLM) module, a Multi-Kernel Gated Refinement (MKGR) module, and a $3 \times 3$ convolutional layer, with residual connections applied to facilitate information flow. Pre-layer normalization (Pre-LN) and residual connections are employed for both the GLM and MKGR modules. After the deep feature extraction, a global residual connection is introduced to fuse shallow and deep features. Finally, a $3 \times 3$ convolution adjusts the channel dimension for upsampling, followed by a PixelShuffle layer~\citep{shi2016real} to reconstruct the high-resolution output $I_{HR}$.

\subsection{Global--Local Modeling module}
\label{subsec:fsdm}

As illustrated in Fig.~\ref{fig:gldnet}(b), the GLM module separates low- and high-frequency components and assigns dedicated operators to global and local modeling. Low-frequency components capture smooth, large-scale intensity variations that correspond to global structures, while high-frequency components encode local details such as edges, textures, and fine structures. This distinction is particularly relevant to thermal imagery, which is characterized by low contrast, low signal-to-noise ratio (SNR), blurred edges, and limited texture. High-frequency information is important for recovering local structures. We therefore explicitly decouple global and local modeling in the GLM module and assign each component an appropriate computationally efficient operator.

\noindent \textbf{Frequency Decomposition.}
We adopt the two-dimensional discrete cosine transform (DCT-II) to obtain a real-valued spectral representation for frequency decomposition. The DCT is well suited to our frequency-aware design because of its strong energy-compaction property, which concentrates dominant signal content in low-frequency coefficients and facilitates the separation of large-scale structures from weaker high-frequency details. Moreover, unlike the FFT used in AFNO~\citep{guibas2021adaptive}, the DCT corresponds to an even (mirror) extension rather than the periodic extension associated with the FFT, thereby avoiding potential wrap-around artifacts near feature-map boundaries. Its purely real-valued coefficients also allow the neural operator to operate entirely on real-valued tensors, eliminating the need for explicit complex-valued operations in spectral feature processing. These properties provide a natural basis for our DCT-based global--local frequency decomposition.

Given an input feature map $X_{in} \in \mathbb{R}^{H \times W \times C}$, we apply a 2D discrete cosine transform (DCT) to obtain spectral coefficients:

\begin{equation}
    Y = \mathcal{DCT}(X_{in}) \in \mathbb{R}^{H \times W \times C}.
\end{equation}

A binary low-pass mask $M \in \{0,1\}^{H \times W}$ is constructed by setting the top-left $H_p \times W_p$ region to 1 and the remaining elements to 0, where the size of low-frequency region is determined by a truncation ratio $\rho \in (0,1)$:

\begin{equation}
    \begin{aligned}
    H_p = \max(1, \mathrm{round}(\rho H)), \quad
    W_p = \max(1, \mathrm{round}(\rho W)).
    \end{aligned}
\end{equation}

The DCT coefficients are then separated into low- and high-frequency components:

\begin{equation}
    Y_{low} = M \odot Y, \quad
    Y_{high} = (1-M) \odot Y,
\end{equation}
where $\odot$ denotes element-wise multiplication, $Y_{low}$ and $Y_{high}$ denote the low- and high-frequency spectral coefficients, respectively.

\noindent \textbf{Global Modeling.}
The low-frequency component $Y_{low}$ encodes smooth, large-scale structures and its low-frequency region is therefore processed by ACNO to capture long-range dependencies. Since it is already represented in the DCT domain, no additional transform is required. For efficiency, $Y_{low}$ is cropped to size of $H_p \times W_p$ to retain only low-frequency coefficients before following processing.

ACNO adapts the Adaptive Fourier Neural Operator (AFNO)~\citep{guibas2021adaptive} by replacing its FFT with the DCT. The underlying token-mixing formulation of AFNO only requires an invertible transform that maps spatial tokens to a spectral basis, performs channel mixing, and maps the resulting coefficients back to the spatial domain. Thus, the DCT can be directly incorporated into the same framework while providing the aforementioned advantages for image features.

Following AFNO, ACNO introduces block-diagonal weight structures to achieve a favorable capacity--efficiency trade-off in channel mixing. The channel dimension is divided into $k$ groups of size $C/k$, and a two-layer MLP performs channel mixing within each group for every spectral token:

\begin{equation}
\hat{y}_{i,j}^{(l)} = W_{2}^{(l)}\,\sigma\!\left(W_{1}^{(l)} y_{i,j}^{(l)}\right) + b^{(l)}, \quad l=1,\dots,k,
\end{equation}
where $y_{i,j}^{(l)}$ denotes the $l$-th channel group of the spectral token at position $(i,j)$, $\sigma(\cdot)$ is an activation function, and $W_1^{(l)}$, $W_2^{(l)}$, and $b^{(l)}$ are shared across all tokens.

After channel mixing, a soft-thresholding operator $S_{\lambda}\{\cdot\}$ promotes sparsity by suppressing insignificant spectral responses:

\begin{equation}
\begin{aligned}
\tilde{y}_{i,j} = S_{\lambda}\{\hat{y}_{i,j}\}, \quad
S_{\lambda}(x) = \mathrm{sign}(x)\,\max\{|x| - \lambda,\, 0\}.
\end{aligned}
\end{equation}

The processed coefficients $\tilde{Y}$ are padded back to full size with zeros in the high-frequency region and transformed to the spatial domain by the inverse DCT:

\begin{equation}
X'_{low} = \mathcal{DCT}^{-1}(\tilde{Y}).
\end{equation}

\noindent \textbf{Local Modeling.}
In parallel, the high-frequency component $Y_{high}$ is transformed back to the spatial domain by the inverse DCT and processed by a $3 \times 3$ depth-wise convolution (DWConv) to capture local spatial dependencies:

\begin{equation}
    X'_{high} = \mathrm{DWConv}_{3 \times 3}\left(\mathcal{DCT}^{-1}(Y_{high})\right).
\end{equation}

\noindent \textbf{Feature Fusion.}
Finally, the globally modeled low-frequency feature and the locally refined high-frequency feature are fused by element-wise addition:

\begin{equation}
    X_{out} = X'_{low} + X'_{high}.
\end{equation}

\subsection{Multi-Kernel Gated Refinement module}
\label{subsec:mkgfn}
Thermal images typically exhibit a low SNR, making noise suppression critical for accurate reconstruction. The MKGR module addresses this by enhancing salient features and suppressing less informative responses through multi-kernel gating.

As shown in Fig.~\ref{fig:gldnet}(c), the input feature is first expanded along the channel dimension by a factor of two using a $1 \times 1$ convolution, and the expanded features are evenly split into a gating branch and a skip branch.

In the gating branch, a $3 \times 3$ depth-wise convolution is applied, and the output is split channel-wise into three groups that are processed by depth-wise convolutions with kernel sizes $\{1 \times 1, 3 \times 3, 5 \times 5\}$ to capture multi-scale spatial context. The outputs are concatenated and passed through a GELU activation to produce the gating map.

The gating map modulates the skip branch via element-wise multiplication, selectively amplifying informative features and suppressing less informative responses. A final $1 \times 1$ convolution mixes the channels.

\subsection{Complexity Analysis}
\label{subsec:complexity}
We compare the computational complexity of GLM module with self-attention. Let $N = H \times W$ denote the number of tokens at a spatial resolution of $H \times W$. Standard self-attention incurs $\mathcal{O}(N^2)$ computational complexity, which becomes increasingly expensive as the spatial resolution grows.

The GLM module adopts a decoupled frequency-domain design. In the low-frequency branch, the DCT and inverse DCT each have $\mathcal{O}(N\log N)$ complexity, while channel-mixing is applied to each token independently and has $\mathcal{O}(N)$ complexity. In the high-frequency branch, the inverse DCT followed by depthwise convolution also has an overall complexity of $\mathcal{O}(N\log N)$, with the convolution itself scaling linearly with $N$. Therefore, the overall complexity of a GLM module remains approximately $\mathcal{O}(N\log N)$, substantially lower than the quadratic complexity of self-attention.

By replacing dense token interactions with frequency-domain global modeling and lightweight local refinement, GLM module provides global--local decoupled modeling with approximately $\mathcal{O}(N\log N)$ complexity instead of the quadratic complexity of self-attention.

\section{Experiments}
\label{sec:experiments}

\subsection{Datasets and implementation}
\label{subsec:settings}

\noindent \textbf{Datasets and Evaluation Metrics.}
We evaluate GLDNet at two SR scale factors ($\times 2$ and $\times 4$) on the publicly available FLIR~\citep{flir_adas} and LLVIP~\citep{jia2021llvip} thermal image datasets. FLIR contains thermal images captured in diverse urban driving scenarios under both daytime and nighttime conditions. We randomly sample 2,500 FLIR images, divided into 2,000 training images, 250 validation images, and 250 test images. LLVIP consists of spatially and temporally aligned visible--infrared image pairs collected primarily under low-light conditions. Our LLVIP split contains 15,488 infrared images, including 10,823 images for training, 1,202 for validation, and 3,463 for testing. For each scale factor, the low-resolution (LR) inputs are synthesized by applying bicubic downsampling to the corresponding high-resolution (HR) images. Reconstruction quality is measured using Peak Signal-to-Noise Ratio (PSNR) and Structural Similarity Index (SSIM)~\citep{wang2004image}, where higher values indicate better reconstruction fidelity.

\noindent \textbf{Implementation Details.}  We develop two variants of GLDNet, namely GLDNet-Light and GLDNet, which comprise 12 and 18 GLD blocks, respectively, and both employ 60 feature channels. The models are trained with the following configuration. The truncation ratio $\rho$ for frequency decomposition is set to 0.25. In ACNO, the number of blocks for block-diagonal weight is set to 5 to balance effectiveness and efficiency, and the sparsity threshold is set to 0.01, following AFNO~\citep{guibas2021adaptive}. The model is optimized using the Adam optimizer \citep{kinga2015method} ($\beta_1=0.9$, $\beta_2=0.99$) by minimizing the $L_1$ loss. The learning rate is initialized to $2 \times 10^{-4}$ and halved at $250\text{K}$, $400\text{K}$, $450\text{K}$, and $475\text{K}$ iterations out of a total of $500\text{K}$ training iterations. Additionally, during training, we augment the data by randomly applying horizontal flips and rotations of $90^{\circ}$, $180^{\circ}$, and $270^{\circ}$. All experiments were implemented in the PyTorch framework and conducted on four NVIDIA GeForce RTX 4090 GPUs.

\begin{table}[tbp]
\centering

\caption{Quantitative comparison with state-of-the-art lightweight methods on FLIR and LLVIP datasets. For each dataset, scale, and metric, the \underline{\textbf{best}}, \textbf{second-best}, and \underline{third-best} scores are marked.}
\label{tab:quantitative}
\small
\setlength{\tabcolsep}{4pt}
\begin{tabular*}{\linewidth}{@{\extracolsep{\fill}}lcccccc@{}}
\toprule
\multirow{2}{*}{Method} & \multirow{2}{*}{Scale} & \multirow{2}{*}{\shortstack{Params\\(K)}} & \multicolumn{2}{c}{FLIR} & \multicolumn{2}{c}{LLVIP} \\
\cmidrule(lr){4-5}\cmidrule(l){6-7}
 & & & PSNR$\uparrow$ & SSIM$\uparrow$ & PSNR$\uparrow$ & SSIM$\uparrow$ \\
\midrule
FSRCNN \textcolor{gray}{\textit{[ECCV 2016]}} \citep{dong2016accelerating}   & \multirow{15}{*}{$\times 2$} & 12   & 32.47 & 0.8217 & 48.87 & 0.9941 \\
EDSR-baseline \textcolor{gray}{\textit{[CVPRW 2017]}} \citep{lim2017enhanced} & & 1370 & 33.14 & 0.8326 & 49.21 & 0.9950 \\
CARN \textcolor{gray}{\textit{[ECCV 2018]}} \citep{ahn2018fast}         & & 1592 & 34.39 & 0.8391 & 48.90 & 0.9947 \\
IMDN \textcolor{gray}{\textit{[ACM MM 2019]}} \citep{hui2019lightweight} & & 694  & 34.70 & 0.8415 & 49.24 & 0.9948 \\
TherISuRNet \textcolor{gray}{\textit{[CVPRW 2020]}} \citep{chudasama2020therisurnet} & & 3902 & 34.67 & 0.8399 & 49.27 & 0.9951 \\
ChaSNet \textcolor{gray}{\textit{[CVPRW 2021]}} \citep{prajapati2021channel} & & 3213 & 34.85 & 0.8437 & 49.29 & 0.9949 \\
SwinIR-Light \textcolor{gray}{\textit{[ICCVW 2021]}} \citep{liang2021swinir} & & 910  & 34.82 & 0.8430 & 49.30 & 0.9946 \\
ShuffleMixer \textcolor{gray}{\textit{[NeurIPS 2022]}} \citep{sun2022shufflemixer}  & & 394  & 34.76 & 0.8425 & 49.34 & 0.9951 \\
DAT-Light \textcolor{gray}{\textit{[ICCV 2023]}} \citep{chen2023dual}   & & 553  & 34.90 & 0.8442 & \textbf{49.43} & \textbf{0.9955} \\
DASR \textcolor{gray}{\textit{[IPT 2023]}} \citep{liang2023dasr} & & 1140 & \underline{34.92} & 0.8448 & 49.28 & 0.9950 \\
SMFANet \textcolor{gray}{\textit{[ECCV 2024]}} \citep{zheng2024smfanet} & & 480  & 34.90 & 0.8451 & 49.32 & 0.9950 \\
FreqFormer \textcolor{gray}{\textit{[IJCAI 2024]}} \citep{dai2024freqformer} & & 870 & 34.88 & 0.8446 & 49.29 & 0.9948 \\
CATANet \textcolor{gray}{\textit{[CVPR 2025]}} \citep{liu2025catanet} & & 477   & \textbf{34.95} & \textbf{0.8455} & \underline{49.40} & \underline{0.9952} \\
GLDNet-Light (Ours)             & & 377  & 34.90 & \underline{0.8452} & \underline{49.40} & \textbf{0.9955} \\
GLDNet (Ours)             & & 545  & \underline{\textbf{35.06}} & \underline{\textbf{0.8462}} & \underline{\textbf{49.51}} & \underline{\textbf{0.9958}} \\
\midrule
FSRCNN \textcolor{gray}{\textit{[ECCV 2016]}} \citep{dong2016accelerating}   & \multirow{15}{*}{$\times 4$} & 12   & 29.72 & 0.7327 & 40.82 & 0.9801 \\
EDSR-baseline \textcolor{gray}{\textit{[CVPRW 2017]}} \citep{lim2017enhanced} & & 1518 & 29.78 & 0.7330 & 40.96 & 0.9809 \\
CARN \textcolor{gray}{\textit{[ECCV 2018]}} \citep{ahn2018fast}         & & 1592 & 30.41 & 0.7356 & 40.87 & 0.9806 \\
IMDN \textcolor{gray}{\textit{[ACM MM 2019]}} \citep{hui2019lightweight} & & 715  & 30.53 & 0.7420 & 40.98 & 0.9812 \\
TherISuRNet \textcolor{gray}{\textit{[CVPRW 2020]}} \citep{chudasama2020therisurnet} & & 3911 & 30.52 & 0.7422 & 41.01 & 0.9811 \\
ChaSNet \textcolor{gray}{\textit{[CVPRW 2021]}} \citep{prajapati2021channel} & & 14479 & 30.89 & 0.7491 & 41.02 & 0.9812 \\
SwinIR-Light \textcolor{gray}{\textit{[ICCVW 2021]}} \citep{liang2021swinir} & & 930  & 30.92 & 0.7501 & 41.04 & 0.9813 \\
ShuffleMixer \textcolor{gray}{\textit{[NeurIPS 2022]}} \citep{sun2022shufflemixer}  & & 411  & 30.85 & 0.7487 & 40.97 & 0.9811 \\
DAT-Light \textcolor{gray}{\textit{[ICCV 2023]}} \citep{chen2023dual}   & & 573  & 31.21 & 0.7530 & \textbf{41.24} & \underline{0.9818} \\
DASR \textcolor{gray}{\textit{[IPT 2023]}} \citep{liang2023dasr} & & 1280 & 31.24 & 0.7531 & 41.00 & 0.9810 \\
SMFANet \textcolor{gray}{\textit{[ECCV 2024]}} \citep{zheng2024smfanet} & & 496  & 31.30 & 0.7537 & 41.10 & 0.9814 \\
FreqFormer \textcolor{gray}{\textit{[IJCAI 2024]}} \citep{dai2024freqformer} & & 889 & 31.24 & 0.7530 & 41.06 & 0.9811 \\
CATANet \textcolor{gray}{\textit{[CVPR 2025]}} \citep{liu2025catanet} & & 535   & \textbf{31.35} & \textbf{0.7541} & 41.16 & 0.9816 \\
GLDNet-Light (Ours)             & & 397  & \underline{31.32} & \underline{0.7539} & \underline{41.23} & \textbf{0.9820} \\
GLDNet (Ours)             & & 565  & \underline{\textbf{31.43}} & \underline{\textbf{0.7550}} & \underline{\textbf{41.26}} & \underline{\textbf{0.9822}} \\
\bottomrule
\end{tabular*}
\end{table}

\subsection{Comparison with State-of-the-Art Methods}
\label{subsec:sota}

\noindent \textbf{Quantitative Comparison.}
We compare GLDNet with representative lightweight SR methods for which publicly available implementations allow reproducible evaluation under our experimental settings. The CNN-based methods include FSRCNN~\citep{dong2016accelerating}, EDSR-baseline~\citep{lim2017enhanced}, CARN~\citep{ahn2018fast}, IMDN~\citep{hui2019lightweight}, TherISuRNet~\citep{chudasama2020therisurnet}, ChaSNet~\citep{prajapati2021channel}, ShuffleMixer~\citep{sun2022shufflemixer}, and SMFANet~\citep{zheng2024smfanet}, while the Transformer-based methods include SwinIR-Light~\citep{liang2021swinir}, DAT-Light~\citep{chen2023dual}, DASR~\citep{liang2023dasr}, FreqFormer~\citep{dai2024freqformer}, and CATANet~\citep{liu2025catanet}. Among these methods, TherISuRNet, ChaSNet, and DASR are specifically designed for infrared image super-resolution. Table~\ref{tab:quantitative} reports the PSNR, SSIM, and parameter count of these methods on FLIR and LLVIP at $\times 2$ and $\times 4$ scales. Their computational costs, including FLOPs, peak GPU memory consumption, and average inference latency at $\times 4$, are further compared in Table~\ref{tab:runtime_memory}.

As shown in Table~\ref{tab:quantitative}, GLDNet achieves the best PSNR and SSIM on both datasets at both scaling factors. GLDNet-Light also delivers competitive reconstruction performance, generally ranking among the top three methods. These results demonstrate the strong reconstruction capabilities of both models. At $\times 2$, CATANet is the strongest baseline on FLIR, while DAT-Light achieves the highest PSNR among the baselines on LLVIP. GLDNet improves over CATANet by 0.11~dB in PSNR and 0.0007 in SSIM on FLIR. Compared with DAT-Light, GLDNet achieves a PSNR gain of 0.16~dB on FLIR and 0.08~dB on LLVIP. It also outperforms the infrared-specific DASR by 0.14~dB and 0.23~dB in PSNR on FLIR and LLVIP, respectively, while using 52.2\% fewer parameters.

At $\times 4$, GLDNet again achieves the best results on both datasets. On FLIR, it surpasses the strongest baseline, CATANet, by 0.08~dB in PSNR and 0.0009 in SSIM. On LLVIP, GLDNet also achieves the highest PSNR and SSIM, while GLDNet-Light ranks second in SSIM and third in PSNR. Compared with DAT-Light, the strongest baseline in terms of PSNR on LLVIP, GLDNet improves PSNR by 0.22~dB on FLIR and 0.02~dB on LLVIP. Relative to the infrared-specific DASR, it achieves PSNR gains of 0.19~dB and 0.26~dB on the two datasets, respectively, with 55.9\% fewer parameters. These comparisons demonstrate the effectiveness of GLDNet across different thermal image datasets and scaling factors.

\begin{figure}
\centering
\includegraphics[width=\textwidth,height=0.74\textheight,keepaspectratio]{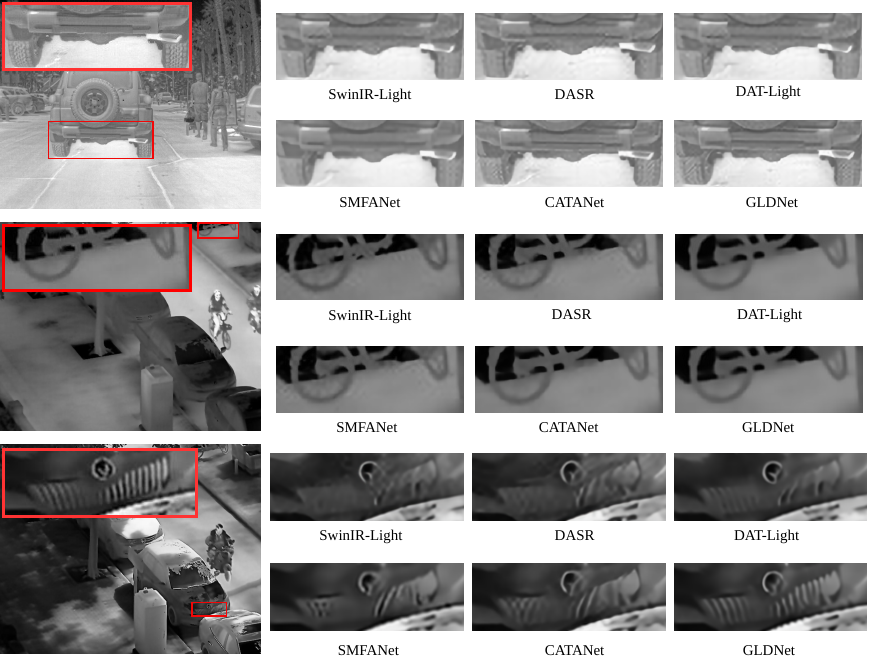}
\caption{Qualitative comparison on FLIR (top row) and LLVIP (middle and bottom rows) for $\times 4$ SR. GLDNet recovers sharper object boundaries and more coherent local structures than representative lightweight baselines.}
\label{fig:vis_compare}
\end{figure}

\begin{table}[tbp]
    \centering
    \caption{Computational efficiency of representative methods for $\times 4$ SR on a $1280 \times 720$ HR image. FLOPs, peak GPU memory, and average inference latency are evaluated under identical hardware and software settings.}
    \label{tab:runtime_memory}
    \begin{tabular*}{0.74\linewidth}{@{\extracolsep{\fill}}cccc@{}}
        \toprule
        Method & \makecell[c]{FLOPs\\(G)} & \makecell[c]{GPU Mem.\\(MB)} & \makecell[c]{Latency\\(ms)} \\
        \midrule
        IMDN & 41 & 212.26 & 12.37 \\
        ShuffleMixer & 28 & 468.31 & 23.92 \\
        SwinIR-Light & 65 & 494.10 & 190.03 \\
        DAT-Light & 50 & 648.25 & 346.67 \\
        SMFANet & 28 & 242.18 & 19.70 \\
        FreqFormer & 52 & 689.82 & 351.27 \\
        CATANet & 82 & 1811.30 & 90.89 \\
        GLDNet-Light & 21 & 291.28 & 34.13 \\
        GLDNet & 30 & 303.34 & 51.10 \\
        \bottomrule
    \end{tabular*}
\end{table}

Table~\ref{tab:runtime_memory} compares the computational costs of representative lightweight SR methods on FLIR at $\times 4$. GLDNet requires 30~G FLOPs, 303.34~MB of peak GPU memory, and 51.10~ms per image. In terms of computational complexity, it reduces FLOPs by 63.4\% compared with CATANet and by 40.0\% compared with DAT-Light. It also achieves substantially lower inference latency than the Transformer-based SwinIR-Light and DAT-Light, reducing latency by 73.1\% and 85.3\%, respectively. Their corresponding peak GPU memory reductions are 38.6\% and 53.2\%. GLDNet-Light further reduces the computational cost to 21~G FLOPs, 291.28~MB of peak GPU memory, and 34.13~ms per image.

Although IMDN and SMFANet have lower memory consumption and inference latency than GLDNet, the proposed models generally provide better reconstruction quality. In particular, GLDNet-Light achieves comparable or better results than SMFANet across the two datasets and scaling factors. Taken together, the quantitative and computational comparisons demonstrate that GLDNet provides a favorable trade-off between reconstruction accuracy and computational efficiency.

\noindent \textbf{Visual Comparison.}
\label{subsec:quantitative}
Figure~\ref{fig:vis_compare} presents a qualitative comparison of $\times 4$ super-resolution results on thermal images from the FLIR and LLVIP datasets. The left side shows the HR thermal images with highlighted regions of interest (RoIs), while the right side displays enlarged SR results from five baseline methods and the proposed GLDNet for the corresponding regions.

Overall, GLDNet produces sharper boundaries and clearer structural details with fewer artifacts than lightweight baselines. In the rear-of-vehicle RoI (top row), GLDNet reconstructs clearer contours and more realistic textures compared to other methods. In the bike RoI (second row), the compared baselines tend to blur fine structures or introduce artifacts, whereas GLDNet yields sharper and more coherent contours. In the car front grille RoI (bottom row), GLDNet preserves clearer edges and structural details, effectively avoiding the over-smoothing and severe distortion observed in other results.

\subsection{Ablation Studies}
\label{subsec:ablation}

We conduct ablation studies on the FLIR dataset under the $\times 4$ super-resolution setting to investigate the contributions of the proposed architectural components and design choices in GLDNet. Unless otherwise specified, all experiments are performed under identical training and evaluation settings.

\noindent \textbf{Effectiveness of the Architectural Components.}
We first investigate the contributions of the GLM and MKGR modules by constructing five progressively enhanced variants. The first variant uses ACNO followed by a feed-forward network (FFN)~\citep{vaswani2017attention}, without depthwise convolution (DW-Conv) or frequency decomposition (Decoupling). The second variant introduces a parallel depthwise convolution branch alongside ACNO, while retaining the original feature representation without frequency decomposition. The third variant introduces the full GLM design, which explicitly decomposes feature maps into low- and high-frequency components and assigns ACNO to the low-frequency branch for global modeling and depthwise convolution to the high-frequency branch for local refinement. Based on this configuration, the fourth variant replaces FFN with a gated depthwise feed-forward network (GDFN), while the fifth variant adopts the proposed MKGR module.

As shown in Table~\ref{tab:ablation}, introducing the depthwise convolution branch improves PSNR by 0.11~dB and SSIM by 0.0019 over the baseline. Further incorporating explicit frequency decomposition yields additional gains of 0.13~dB in PSNR and 0.0007 in SSIM, highlighting the benefit of decoupling global and local feature modeling according to frequency components. Replacing FFN with GDFN further improves PSNR by 0.05~dB and SSIM by 0.0005, indicating the benefit of gated feature refinement. Finally, the proposed MKGR achieves additional gains of 0.11~dB in PSNR and 0.0010 in SSIM over GDFN. These results validate the effectiveness of the proposed multi-kernel gated refinement design.

\begin{table}[tbp]
    \centering

    \caption{Ablation study of the proposed architectural components of GLDNet.}
    \label{tab:ablation}
    \begin{tabular*}{0.74\linewidth}{@{\extracolsep{\fill}}ccccc@{}}
        \toprule
        \multicolumn{2}{c}{GLM Module}
        & \multirow[c]{2}{*}[-3pt]{\makecell[c]{MKGR\\Module}}
        & \multirow[c]{2}{*}[-3pt]{PSNR$\uparrow$}
        & \multirow[c]{2}{*}[-3pt]{SSIM$\uparrow$} \\
        \cmidrule(lr){1-2}
        DW-Conv & Decoupling & & & \\
        \midrule
        $\times$     & $\times$     & FFN     & 31.03 & 0.7509 \\
        $\checkmark$ & $\times$     & FFN     & 31.14 & 0.7528 \\
        $\checkmark$ & $\checkmark$ & FFN     & 31.27 & 0.7535 \\
        $\checkmark$ & $\checkmark$ & GDFN    & 31.32 & 0.7540 \\
        $\checkmark$ & $\checkmark$ & \textbf{MKGR} & \textbf{31.43} & \textbf{0.7550} \\
        \bottomrule
    \end{tabular*}
\end{table}

\noindent \textbf{FFT vs. DCT for Spectral Global Modeling}
To evaluate the effect of the spectral transform used for global modeling, we construct a matched FFT-based variant, denoted as GLDNet-FFT, by replacing the DCT with the FFT (specially, 2D real-input FFT), while retaining the same low-frequency cropping and subsequent spectral channel-mixing operations. The cropped frequency representation is processed using AFNO-style channel mixing, analogous to the DCT--ACNO pipeline in GLDNet-DCT. As shown in Table~\ref{tab:fft_dct}, GLDNet-DCT achieves comparable reconstruction quality to GLDNet-FFT, with a slight PSNR improvement (31.43 vs.~31.41~dB) and identical SSIM (0.7550). More importantly, GLDNet-DCT reduces inference latency from 59.43~ms to 51.10~ms, FLOPs from 33.21~G to 30.27~G, and the parameter count from 594.83~K to 565.36~K. These results indicate that the DCT-based spectral representation provides a more computationally efficient alternative to the FFT-based one without compromising reconstruction quality.

We further analyze the computational differences between the two implementations. Both FFT and DCT have $\mathcal{O}(N\log N)$ transform complexity, making their asymptotic transform costs comparable. The main difference in our implementation arises from the spectral channel-mixing operations after frequency cropping. Given a truncation ratio of $\rho$, a channel dimension of $d$, and $k$ channel groups, the AFNO channel mixing requires $4\rho^2N\frac{d^2}{k}$ multiplications and $4\left(\frac{d^2}{k}+d\right)$ parameters, whereas ACNO requires $2\rho^2N\frac{d^2}{k}$ multiplications and $2\left(\frac{d^2}{k}+d\right)$ parameters. Thus, under the same grouping and truncation settings, the complex-valued channel mixing in AFNO requires twice as many multiplications and channel-mixing parameters as the real-valued mixing in ACNO. AFNO also involves additional operations for handling real and imaginary components, which may introduce further runtime overhead. These differences are consistent with the lower FLOPs, parameter count, and inference latency observed for GLDNet-DCT.

\begin{table}[tbp]
    \centering
    \caption{Comparison of FFT- and DCT-based spectral global modeling.}
    \label{tab:fft_dct}
    \begin{tabular*}{0.82\linewidth}{@{\extracolsep{\fill}}cccccc@{}}
        \toprule
        Method
        & PSNR$\uparrow$
        & SSIM$\uparrow$
        & \makecell[c]{Latency\\(ms)$\downarrow$}
        & \makecell[c]{FLOPs\\(G)$\downarrow$}
        & \makecell[c]{Params\\(K)$\downarrow$} \\
        \midrule
        GLDNet-FFT
        & 31.41 & 0.7550 & 59.43 & 33.21 & 594.83 \\
        GLDNet-DCT
        & \textbf{31.43} & \textbf{0.7550} & \textbf{51.10}
        & \textbf{30.27} & \textbf{565.36} \\
        \bottomrule
    \end{tabular*}
\end{table}

\noindent \textbf{Global--Local Feature Fusion Strategies.}
We further compare three strategies for fusing the global and local features in the GLM module: concatenation followed by a $1\times1$ convolution, learnable weighted summation, and element-wise addition. As reported in Table~\ref{tab:fusion_strategy}, element-wise addition achieves the best reconstruction performance, with 31.27~dB PSNR and 0.7535 SSIM, while requiring only 384~K parameters. This parameter count is substantially lower than that of concatenation followed by a $1\times1$ convolution (515~K) and is equal to that of learnable weighted summation. These results suggest that element-wise addition provides an effective and parameter-efficient fusion strategy for combining the global and local features.

\begin{table}[tbp]
    \centering
    \caption{Comparison of different fusion approaches for the GLM module.}
    \label{tab:fusion_strategy}
    \begin{tabular*}{0.80\linewidth}{@{\extracolsep{\fill}}lccc@{}}
        \toprule
        Fusion Approach & Params (K) & PSNR (dB)\,$\uparrow$ & SSIM\,$\uparrow$ \\
        \midrule
        Concat + $1\times1$ Conv       & 515          & 31.21          & 0.7532 \\
        Learnable Weighted Sum         & 384          & 31.16          & 0.7527 \\
        Element-wise Addition & \textbf{384} & \textbf{31.27} & \textbf{0.7535} \\
        \bottomrule
    \end{tabular*}
\end{table}

\subsection{Sensitivity Analysis of the Frequency Decomposition Ratio}
\label{subsec:sensitivity}
To investigate the effect of the frequency decomposition ratio $\rho$ in the GLM module, we evaluate seven candidate values on the FLIR validation set for $\times 4$ super-resolution. As reported in Table~\ref{tab:dct_ratio}, the reconstruction performance generally improves as $\rho$ increases from 0.10 to 0.25, reaching the best PSNR of 32.96~dB and SSIM of 0.7680 at $\rho=0.25$. Further increasing the ratio leads to a slight performance degradation, suggesting that assigning a larger frequency region to ACNO does not necessarily improve reconstruction quality.

Regarding computational cost, both FLOPs and inference latency increase gradually with $\rho$. This is expected because a larger ratio retains more low-frequency DCT coefficients for spectral-domain processing, increasing the computational workload of ACNO. Nevertheless, the variations in computational cost remain relatively small across the tested ratios. Considering both reconstruction quality and computational cost, we select $\rho=0.25$ as the default setting for GLDNet, as it achieves the best reconstruction performance with a modest computational overhead.

\begin{table}[tbp]
    \centering
    \caption{Sensitivity analysis of the frequency decomposition ratio
    $\rho$ in the GLM module.}
    \label{tab:dct_ratio}
    \begin{tabular*}{0.82\linewidth}{@{\extracolsep{\fill}}ccccc@{}}
        \toprule
        Ratio $\rho$ & PSNR (dB)\,$\uparrow$ & SSIM\,$\uparrow$
        & FLOPs (G)\,$\downarrow$ & Latency (ms)\,$\downarrow$ \\
        \midrule
        0.10 & 32.35 & 0.7617 & 30.193 & 49.77 \\
        0.15 & 32.63 & 0.7653 & 30.212 & 50.23 \\
        0.20 & 32.87 & 0.7672 & 30.237 & 50.30 \\
        0.25 & 32.96 & 0.7680 & 30.270 & 50.48 \\
        0.30 & 32.91 & 0.7678 & 30.311 & 50.67 \\
        0.35 & 32.82 & 0.7669 & 30.359 & 50.94 \\
        0.40 & 32.84 & 0.7670 & 30.414 & 51.06 \\
        \bottomrule
    \end{tabular*}
\end{table}

\section{Conclusion}
\label{sec:conclusion}
In this paper, we proposed GLDNet, a lightweight network for thermal image super-resolution that explicitly decouples global and local feature modeling. By assigning different computationally efficient operators to low- and high-frequency components, GLDNet effectively captures long-range dependencies while refining local details within a unified framework.

The proposed network is built by stacking lightweight GLD blocks, each consisting of a \textit{Global--Local Modeling} (GLM) module and a \textit{Multi-Kernel Gated Refinement} (MKGR) module. Specifically, the GLM module employs a DCT-based Adaptive Cosine Neural Operator (ACNO) for spectral-domain global modeling of low-frequency components and depthwise convolution for local refinement of high-frequency components. The MKGR module further enhances feature representation through multi-kernel gating, selectively emphasizing salient thermal structures while suppressing less informative responses. Together, these components enable effective feature modeling with a compact network architecture.

Extensive experiments demonstrate that GLDNet achieves a favorable trade-off between reconstruction quality and computational efficiency, delivering competitive or superior performance compared with representative lightweight TISR methods. These results highlight the effectiveness of combining frequency-aware global--local modeling with efficient operator design and suggest its potential for developing lightweight image reconstruction networks under resource constraints.

\bibliographystyle{plainnat}
\bibliography{sample-base}

\end{document}